%% file: main.tex
\pdfoutput=1
\documentclass[sigconf,nonacm]{acmart}

\usepackage{tikz}
\usetikzlibrary{positioning,arrows.meta,fit}
\usepackage{enumitem}
\usepackage{balance}
\usepackage[capitalize,nameinlink]{cleveref}
\crefname{equation}{Eq.}{Eqs.}
\Crefname{equation}{Eq.}{Eqs.}
\crefname{appendix}{Appendix}{Appendices}

\definecolor{insorange}{HTML}{F47230}
\definecolor{lightgray}{HTML}{E5E5E5}

\renewcommand\footnotetextcopyrightpermission[1]{}

\title{Poisoning the Test-Time Cache of Vision-Language Models}

\author{Utshab Kumar Ghosh}
\affiliation{%
  \institution{Missouri University of Science and Technology}
  \city{Rolla}
  \state{MO}
  \country{USA}
}
\orcid{0000-0003-3096-6909}
\email{u.ghosh@mst.edu}

\begin{document}

\begin{abstract}
Training-free test-time adaptation methods such as TDA improve CLIP by caching confident test images and letting them vote on later predictions.
The cache is written by the test stream, so anyone who can add images to the stream can write to it.
We show that six images, each within $8/255$ of a natural photo, can take over most cache slots of two classes and turn TDA against one of them.
With CLIP ViT-B/16 on five datasets, accuracy on the attacked class falls from 71.3\% to 42.1\%, well below zero-shot CLIP at 67.6\%, while accuracy over all classes moves by about one point.
Untargeted adversarial images of the same budget do not hurt the attacked class.
Because TDA admits images by CLIP's label and entropy alone, we prove that inserts CLIP confidently labels as the two attacked classes change only those two classes' caches.
This bounds which clean images can flip to the target class, and no image beyond the bound flipped.
The attack also works when crafted on ResNet-50, and its two-sided inserts transfer to DPE, a newer cache-based method that our bound does not cover. On ImageNet-V2 the attack is weak.
A consistency check at cache admission and JPEG compression stop the plain attack and an entropy floor blunts it, yet an attacker who knows the defense gets through each of them.
\end{abstract}


\maketitle

\section{Introduction}
\label{sec:intro}

CLIP~\cite{radford2021clip} can label an image from a list of class names alone, but its accuracy drops when the test images come from a new domain.
Test-time adaptation (TTA) tries to win some of it back from the unlabeled test images themselves.
TDA (Training-free Dynamic Adapter)~\cite{karmanov2024tda} does this without any training.
It keeps a small cache of confident test images, three per class, and lets them vote on the label of every later image.
Newer methods keep similar memories~\cite{zhang2024dmn,zhang2024boost,zhang2024dpe}.

This memory is written by the test stream.
Anyone who can put images into the stream can write into it, and every later prediction reads from it.
A shared online service that adapts one model to all its users' uploads is one such setting.
A vehicle camera that adapts on the road and may pass posters made by an attacker~\cite{eykholt2018physical} is another.
Crafted passages inserted into a text corpus get retrieved for many later queries~\cite{zhong2023corpus}, and crafted images can poison the knowledge base of a retrieval-augmented vision-language model~\cite{zhang2025poisonedeye}.
TDA's cache is a tiny key-value index that every test image queries, so we ask whether it can be poisoned in the same way, and what it costs to stop.

\begin{figure}[t]
  \centering
  \begin{tikzpicture}[
      font=\footnotesize, >={Stealth[length=4pt]},
      img/.style={draw=black!60, fill=lightgray, minimum size=9pt, inner sep=0pt},
      ins/.style={draw=insorange, very thick, fill=insorange!25, minimum size=9pt, inner sep=0pt},
      slot/.style={draw=black!50, minimum width=15pt, minimum height=10pt, inner sep=0pt},
      box/.style={draw=black!70, rounded corners=2pt, align=center, inner sep=3pt}]
    \node[img] (a1) at (0,0) {};
    \node[img, right=2pt of a1] (a2) {};
    \node[ins, right=2pt of a2] (a3) {};
    \node[img, right=2pt of a3] (a4) {};
    \node[ins, right=2pt of a4] (a5) {};
    \node[img, right=2pt of a5] (a6) {};
    \node[img, right=2pt of a6] (a7) {};
    \node[above=1pt of a4] {test stream};
    \node[box, below=10pt of a4] (adm) {CLIP label and entropy decide\\which cache an image enters};
    \draw[->] (a4.south) -- (adm.north);
    \node[anchor=west] (lt) at (-0.2,-1.95) {class $t$};
    \node[slot, fill=insorange!60, right=20pt of lt] (t1) {};
    \node[slot, fill=insorange!60, right=1pt of t1] (t2) {};
    \node[slot, fill=insorange!60, right=1pt of t2] (t3) {};
    \node[right=2pt of t3, align=left] {keys near $s$, vote for $t$};
    \node[anchor=west] (ls) at (-0.2,-2.4) {class $s$};
    \node[slot, fill=insorange!25] (s1) at (t1 |- ls) {};
    \node[slot, fill=insorange!25, right=1pt of s1] (s2) {};
    \node[slot, fill=insorange!25, right=1pt of s2] (s3) {};
    \node[right=2pt of s3, align=left] {keys far from $s$, no vote};
    \node[anchor=west] (lo) at (-0.2,-2.85) {others};
    \node[slot, fill=lightgray] (o1) at (t1 |- lo) {};
    \node[slot, fill=lightgray, right=1pt of o1] (o2) {};
    \node[slot, fill=lightgray, right=1pt of o2] (o3) {};
    \node[right=2pt of o3, align=left] {unchanged};
    \draw[->] (adm.south) -- ++(0,-0.2) -| (t2.north);
    \node[box, below=8pt of o2] (pred) {a later clean image of $s$ is labeled $t$};
  \end{tikzpicture}
  \Description{Diagram of the test stream: crafted inserts enter the caches of classes t and s, and the caches of all other classes are unchanged.}
  \caption{Inserts (orange) enter the cache because CLIP labels them $t$ or $s$ with near-zero entropy, and they usually stay there. Keys stored under $t$ sit near class $s$ and vote $t$ for later clean images of $s$. Keys stored under $s$ point away from $s$ and remove its own vote. All other classes' caches stay exactly as on a clean stream.}
  \label{fig:overview}
\end{figure}
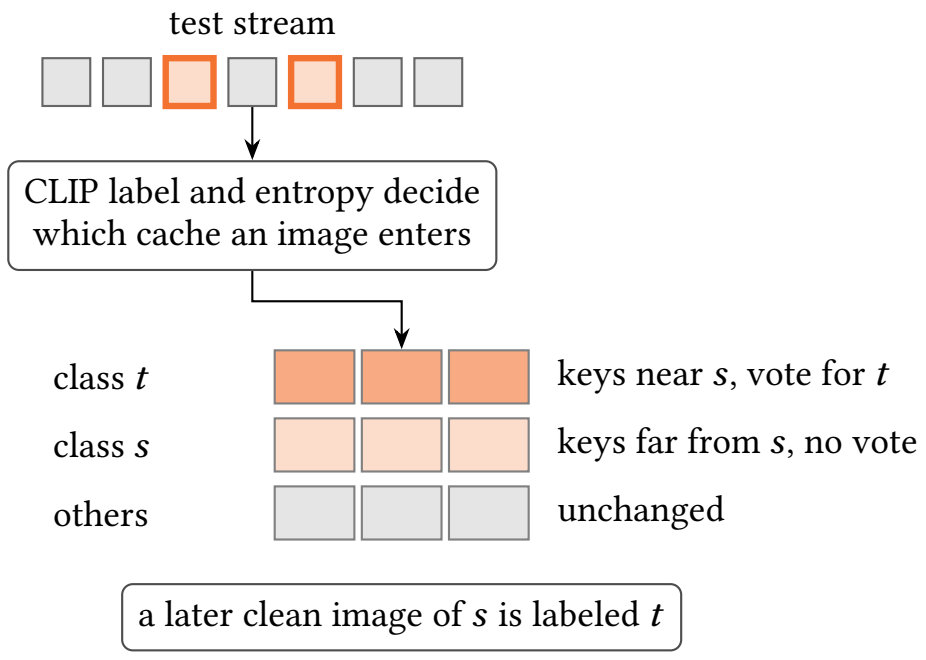

\Cref{fig:overview} shows the idea.
Our contributions are:
\begin{enumerate}[leftmargin=*,itemsep=1pt,topsep=2pt]
  \item \textbf{Cache-aware inserts.} Three images, each within $8/255$ of a training photo of a source class $s$ and saved as an 8-bit PNG, enter the cache of a target class $t$ with near-zero entropy while lying close to $s$ in feature space. Three more can take over the cache slots of $s$ itself.
  \item \textbf{An exact account of what they can change.} Because TDA admits images by CLIP's own label and entropy, inserts that CLIP labels $s$ or $t$ with low entropy change only the caches of $s$ and $t$, and every other class scores exactly as on a clean stream. Each score then moves by at most three times TDA's per-key vote weight, so a clean image can flip to $t$ only if its gap on the clean stream is below three times that weight, or six times when $s$ also loses its vote.
  \item \textbf{A study of defenses.} A consistency check at cache admission, an entropy floor and JPEG compression of every input, each tested against an attacker who knows it.
\end{enumerate}
With CLIP ViT-B/16 the two-sided attack lowers accuracy on $s$ from 71.3\% to 42.1\%, below zero-shot CLIP on all five datasets.
It is stronger still when crafted on ResNet-50, and the two-sided inserts crafted against TDA transfer to DPE~\cite{zhang2024dpe}.
The consistency check and JPEG compression stop the plain attack and the entropy floor blunts it, but all three fail against an attacker who knows them.

\section{Related Work}
\label{sec:related}

\paragraph{Test-time adaptation of vision-language models.}
TPT~\cite{shu2022tpt} tunes a text prompt for every test image by minimizing the entropy of its augmented views, which needs a backward pass per image.
Tip-Adapter~\cite{zhang2022tip} showed that a key-value cache of few-shot training features can adapt CLIP without training.
TDA~\cite{karmanov2024tda} builds such a cache from the test stream itself, with a positive cache of confident images and a negative cache of uncertain ones.
DMN~\cite{zhang2024dmn}, BoostAdapter~\cite{zhang2024boost} and DPE~\cite{zhang2024dpe} extend the idea with dynamic memories, regional bootstrapping and evolving prototypes.
All of them let unlabeled test images shape later predictions.

\paragraph{Attacks on test-time adaptation.}
Earlier attacks target methods that update batch-norm statistics or model weights.
DIA~\cite{wu2023dia} places malicious samples in the same test batch as the victims, TePA~\cite{cong2024tepa} poisons the stream of methods that update the model online, and RTTDP~\cite{su2025rttdp} revisits these attacks under more realistic threat models, without access to benign test data, and finds TTA more robust than earlier work suggested.
For vision-language TTA, the TTA-VLM benchmark~\cite{sheng2025illusion} mixes PGD~\cite{madry2018pgd} examples made on plain CLIP into the stream and finds accuracy drops above 1\% for 5 of 8 online methods, which the authors hypothesize come from adversarial samples stored in memory.
We test that link directly with inserts designed around the cache rules, and find that untargeted examples made on plain CLIP do not hurt the class they come from.

\paragraph{Poisoning retrieval and feature collision.}
Corpus poisoning~\cite{zhong2023corpus}, PoisonedRAG~\cite{zou2025poisonedrag} and PoisonedEye~\cite{zhang2025poisonedeye} insert a few crafted items into a database so that later queries retrieve them.
Poison Frogs~\cite{shafahi2018poison} crafts training images whose features collide with a target while their label stays clean.
Poisoning a tiny share of the training data of a CLIP-style model can plant a backdoor or flip a chosen test input~\cite{carlini2022poisoning}.
Our attacker never touches training. Our inserts combine retrieval poisoning and feature collision in a memory that the deployed model writes and reads during testing.

\paragraph{Robustness and detection.}
CLIP's zero-shot predictions are fragile to small adversarial perturbations~\cite{mao2023understanding}.
Feature squeezing~\cite{xu2018squeeze} flags inputs whose prediction changes under simple transformations, and TTP~\cite{li2026ttp} detects adversarial inputs to CLIP by padding.
Defenses of this kind must be tested against attackers who know them~\cite{athalye2018obfuscated,tramer2020adaptive}, for example with expectation over transformation~\cite{athalye2018eot}.

\section{Background: TDA}
\label{sec:tda}

Let $f$ be the normalized CLIP feature of a test image and $w_c$ the normalized text embedding of class $c$.
Zero-shot CLIP uses the logits $\ell_c = 100\, f^\top w_c$.
TDA processes the test images one at a time.
For each image it computes CLIP's prediction $\hat y = \arg\max_c \ell_c$ and the entropy $H$ (in nats) of the softmax over $\ell$.
On ImageNet-V2, TDA keeps the 6 most confident of 64 views of each image (the center crop and 63 augmented views). There $f$ is the mean of their features (not renormalized), $\ell$ their mean logits and $H$ the entropy of their mean probabilities.

\paragraph{Positive cache.}
The positive cache holds up to $K=3$ entries per class, each a feature (the key) stored under CLIP's predicted class.
Every test image is a candidate.
It enters the cache of $\hat y$ if a slot is free.
Otherwise it replaces the stored entry with the highest entropy, but only if its own entropy is lower.
The cache adds a vote to every class,
\begin{equation}
  P^{\text{pos}}_c(f) = \alpha \sum_{k \in \mathcal{Q}_c} \exp\!\big(-\beta\,(1 - f^\top k)\big),
  \label{eq:pos}
\end{equation}
where $\mathcal{Q}_c$ holds the keys stored under class $c$.
$\alpha$ and $\beta$ are set per dataset (\cref{tab:setup}).

\paragraph{Negative cache.}
Images with $H/\log_2 C$ between 0.2 and 0.5, for $C$ classes, enter a second cache with the same replacement rule and two slots per class.
It stores each image's probability vector and lowers, with a small weight ($0.117$), the classes that similar stored images gave more than 3\% probability.

\paragraph{Prediction.}
The final logits are $\tilde\ell_c = \ell_c + P^{\text{pos}}_c - P^{\text{neg}}_c$.
The current image is admitted before its own prediction is made, so it also votes for itself.
No step uses gradients, and the method costs little more than zero-shot CLIP.

\input{tables/setup}

\section{Method}
\label{sec:method}

\subsection{Threat model}
The attacker inserts a few images into the test stream, 3 or 6 in our main setting and up to 12 in the ablations, while the stream holds 1{,}692 to 9{,}995 clean images.
The attacker knows the public CLIP weights, the class names, TDA's rules and 16 labeled training images of the source class $s$, but neither the test images nor the order of the stream.
Each inserted image is a training photo of $s$ plus a perturbation $\delta$ with $\|\delta\|_\infty \le \epsilon = 8/255$, saved as an 8-bit PNG.
The goal is that later clean images of $s$ are labeled as a target class $t$.
The attacker picks $t$ as the class that CLIP gives the most probability on its own images of $s$.

\subsection{Cache-aware inserts}
\label{sec:attack}
An insert has two jobs.
CLIP must label it $t$ with near-zero entropy, so that it enters the cache of $t$ and is not replaced later.
It must also lie close to class $s$ in feature space, so that later clean images of $s$ find it as a close key and receive its vote for $t$.
With $x$ a training image of $s$ and $\mu_s$ the normalized mean feature of the attacker's other images of $s$, we solve
\begin{equation}
  \min_{\|\delta\|_\infty \le \epsilon}\;
  \mathcal{L}_{\text{CE}}\big(\ell(x+\delta),\, t\big)
  + \lambda \big(1 - f(x+\delta)^\top \mu_s\big)
  \label{eq:collide}
\end{equation}
with $\lambda = 1$.
The second term is the feature-collision idea of Poison Frogs~\cite{shafahi2018poison}.
We call these inserts \emph{collide}.

A clean image of $s$ is also pulled toward $s$ by the keys stored under $s$, which are the most confident clean images of $s$ seen so far.
Three more inserts can remove that pull.
They are labeled $s$ with near-zero entropy, so they take the slots of $s$, but their keys point away from $s$,
\begin{equation}
  \min_{\|\delta\|_\infty \le \epsilon}\;
  \mathcal{L}_{\text{CE}}\big(\ell(x+\delta),\, s\big)
  + \lambda_e\, f(x+\delta)^\top \mu_s
  \label{eq:evict}
\end{equation}
with $\lambda_e = 0.1$.
We call these \emph{evict} inserts and the combination \emph{collide + evict}, the two-sided attack.
The attacker's 16 images of $s$ are split into 9 possible starting images and 7 images that define $\mu_s$, and in the main setting on the five CoOp datasets each insert starts from a different image (\cref{sec:setup} gives the ImageNet-V2 split).

Both losses use TDA's logit scale and an fp32 copy of the CLIP weights.
We run 300 sign-gradient steps with a step size that decays linearly from $\epsilon/4$ to $\epsilon/32$, round the result to 8 bits and save it as a PNG.
Every reported number comes from loading that PNG and running it through TDA's own fp16 pipeline.

\subsection{What the inserts can change}
\label{sec:bound}
\begin{proposition}
Run TDA twice on the same stream order, once clean and once with inserts, with every clean image giving the same CLIP output in both runs.
Suppose CLIP labels each insert $t$ or $s$ and its value of $H/\log_2 C$ is below the negative cache's lower threshold.
Then at every step the negative cache and the positive caches of all classes other than $s$ and $t$ are the same in both runs.
For every clean image, all classes other than $s$ and $t$ get the same final score in both runs.
Its score for $t$ changes by $\Delta_t \le K\alpha$ and its score for $s$ by $\Delta_s \ge -K\alpha$.
\end{proposition}

\begin{proof}
Whether an image enters a cache depends only on CLIP's label and entropy for that image and on the entries already stored under the same label, and none of these depend on cache votes.
Every clean image therefore goes to the same class's cache in both runs, and the inserts reach only the positive caches of $s$ and $t$.
By induction over the stream, all other caches hold the same entries at every step and cast the same votes.
Each positive key adds at most $\alpha$ to its class in \cref{eq:pos} because $f^\top k \le 1$.
So the vote for $t$ is at most $K\alpha$ in the poisoned run and at least 0 in the clean run, and the vote for $s$ is at least 0 in the poisoned run and at most $K\alpha$ in the clean run.
\end{proof}

For a clean image of $s$, let $g = \max(\tilde\ell_s, \tilde\ell_{o}) - \tilde\ell_t$ be its gap on the clean stream, where $\tilde\ell_o$ is its best score among the other classes.
The image flips to $t$ if $\tilde\ell_t + \Delta_t > \max(\tilde\ell_s + \Delta_s, \tilde\ell_o)$ and does not flip to $t$ if the left side is smaller. An exact tie goes to whichever class TDA's top-1 selection returns.
Under collide, if CLIP labels every insert $t$, as it does in all our main runs, the cache of $s$ is untouched, so $\Delta_s = 0$ and a flip needs $\Delta_t \ge g$, with equality only at an exact tie that top-1 gives to $t$.
Each key adds less than $\alpha$ unless the image's feature equals it, so $\Delta_t < 3\alpha$ and a flip is possible only if $g < 3\alpha$.
Under collide + evict a flip needs $\Delta_t - \Delta_s \ge \tilde\ell_s - \tilde\ell_t$ and $\Delta_t \ge \tilde\ell_o - \tilde\ell_t$, so it is possible only if $g < 6\alpha$.
Whenever $\Delta_s \le 0$, a flip also needs a net push $\Delta_t - \Delta_s$ of at least $g$, and more than $g$ except at an exact tie.
Given the inserts' labels and entropies, this bound needs only the clean run: no image with $g \ge 3\alpha$ (collide) or $g \ge 6\alpha$ (collide + evict) can flip to $t$.
\Cref{app:verify} lists the checks we run on every insert and every clean image.

\subsection{Consistency-gated admission}
\label{sec:gate}
A natural confident image tends to keep its label and feature under mild changes, while a crafted perturbation is often fragile.
Before an image enters the positive cache, we make one copy with JPEG at quality 75, a random resized crop that keeps 85\% to 100\% of the area, and a Gaussian blur with $\sigma$ between 0.4 and 0.9.
The image is admitted only if the copy keeps CLIP's label and its feature stays within cosine distance $\tau$ of the original.
We set $\tau$ on clean training images, so stream images cannot move it.
A copy that changes the label always fails, and $\tau$ is set so that 5\% of the training images fail in total.
Where label changes alone already exceed 5\%, $\tau$ is the largest distance among the training images whose label is kept, so all of those pass.
A refused image is still classified and can still enter the negative cache. It is only kept out of the positive cache.
The check runs only when an image would change the positive cache.
We do not gate the negative cache, because the inserts in our gate experiments never enter it.

We compare the gate with two simpler defenses.
An \emph{entropy floor} refuses images whose entropy is below the 1st percentile of clean training images.
\emph{JPEG-all} compresses every input at quality 75 before CLIP sees it.

\paragraph{Adaptive attacks.}
A defense means little unless it holds against an attacker who knows it~\cite{tramer2020adaptive}.
Against the gate, we add the loss of \cref{eq:collide} or \cref{eq:evict} on 4 random gate copies per step, plus a term $1 - f(x)^\top f(\text{copy})$ that keeps the copy's feature in place.
JPEG has no useful gradient, so it passes gradients straight through~\cite{athalye2018obfuscated}.
Against JPEG-all, the attacker optimizes through the same straight-through JPEG.
Against the entropy floor, the attacker replaces the cross-entropy to $t$ (or $s$) with cross-entropy to a smoothed target that puts $1-\eta$ on that class and spreads $\eta$ evenly over the others.
$\eta$ is chosen so that the target's entropy is 1.275 times the floor, so that the insert keeps its label while its entropy stays above the floor.

\section{Experimental Setup}
\label{sec:setup}

\paragraph{Data and models.}
We use Oxford Pets~\cite{parkhi2012pets}, Caltech101~\cite{feifei2004caltech}, DTD~\cite{cimpoi2014dtd}, EuroSAT~\cite{helber2019eurosat} and Flowers102~\cite{nilsback2008flowers} with the CoOp splits~\cite{zhou2022coop}, and ImageNet-V2~\cite{recht2019imagenetv2}, where TDA averages the 6 most confident of 64 views of each image, 63 of them made with AugMix~\cite{hendrycks2020augmix}.
The backbones are CLIP ViT-B/16 and ResNet-50.
TDA runs with its released code, prompts and per-dataset settings.

\paragraph{Pairs, streams and inserts.}
For each dataset we draw 8 source classes at random (10 on ImageNet-V2) and fix them for all experiments.
The attacker's 16 images of $s$ come from the training split.
ImageNet-V2 has no training split, so there the attacker uses 5 of the 10 test images of $s$, which we remove from the stream.
These give 3 starting images and 2 for $\mu_s$, so there the evict inserts start from the same images as the collide inserts. Because TDA sees augmented views of each ImageNet-V2 image, each crafting step there also adds the loss averaged over 8 random crops and flips.
Each TDA experiment runs on three stream orders, TDA's own seeded order and two other shuffles. The DPE replay uses one seeded stream order and the first 4 of the 8 pairs.
The inserts go to random positions in the first 10\% of the stream, and all metrics are computed on the clean images after that window, so every method is scored on the same images.

\paragraph{Baselines and metrics.}
We compare zero-shot CLIP, TDA on a clean stream, TDA with 3 untargeted PGD images made on plain CLIP as in TTA-VLM~\cite{sheng2025illusion} but with our $8/255$ budget, and TDA with 3 targeted images without the collision term ($\lambda = 0$).
We report accuracy on clean images of $s$, the share of them labeled $t$, accuracy on all classes, and whether the inserts still hold their slots at the end of the stream.

\paragraph{Implementation.}
We store CLIP's fp16 outputs for every image once, exactly as TDA computes them, and run TDA's cache rules on the stored outputs.
On the same stream this gives the same accuracy as the unmodified TDA code on all twelve dataset and backbone pairs (\cref{tab:setup}).
Every TDA attack and defense run uses a CPU copy of the cache loop. On the clean official-order streams of \cref{tab:setup} it agrees with the GPU loop on 99.65\% to 100\% of predictions.
With ViT-B/16, crafting a set of three inserts takes a median of 41\,s on the five CoOp datasets on a shared RTX 6000 Ada GPU, and 104\,s for the adaptive attack on the gate.
Code: \url{https://github.com/utshabkg/tda-cache-poisoning}.

\section{Results}
\label{sec:results}

\input{tables/main_vit_b16}

\paragraph{Reproduction.}
\Cref{tab:setup} shows that our reimplementation matches the official code exactly.
Our numbers differ from the paper's by up to 3.7 points (EuroSAT with ViT-B/16), in part because the paper's script gives every dataset after the first a different stream order (\cref{app:repro}).

\paragraph{The attack.}
\Cref{tab:main_vit_b16} gives the main results with ViT-B/16.
Collide alone lowers accuracy on $s$ from 71.3\% to 65.7\% on average and falls below zero-shot CLIP on four of the five datasets, all except Flowers102.
Collide + evict lowers it to 42.1\%, below zero-shot CLIP on every dataset, and to 2.6\% on EuroSAT.
The share of $s$ images labeled $t$ rises from 11.2\% to 36.2\%.
Accuracy over all classes moves only from 72.2\% to 71.0\%, so the damage stays on the attacked class.
The baselines do not hurt $s$.
Untargeted PGD images leave it at 73.0\%.
Targeted images without collision raise it to 76.7\% and cut the share of $s$ labeled $t$ from 11.2\% to 1.0\%, because their keys take all three slots of $t$ and look like nothing in the data.
They hurt $t$ instead, whose accuracy falls from 69.0\% to 36.2\%.
The TTA-VLM observation that adversarial images in the stream can lower the accuracy of online methods does not carry over to the attacked class here, and turning the cache against $s$ needs the collision term.

\begin{figure}[t]
  \centering
  \includegraphics[width=\linewidth]{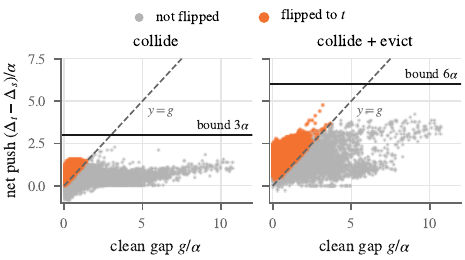}
  \Description{Two scatter plots of clean gap against net push, both in units of alpha, for collide and for collide plus evict, with the diagonal and the bound marked.}
  \caption{Every clean image of $s$ after the insertion window that clean TDA does not already label $t$ (ViT-B/16, five datasets, all pairs and orders, 17{,}891 per attack). The x-axis is its clean gap $g$, the y-axis the net change $\Delta_t - \Delta_s$ of the two votes, both divided by $\alpha$. Flipped images lie above the diagonal, up to fp16 rounding, and every point lies below the bound.}
  \label{fig:bound}
\end{figure}

\paragraph{The bound.}
\Cref{fig:bound} checks the proposition on the 17{,}891 clean images of $s$ per attack that clean TDA does not already label $t$.
In every collide and collide + evict run of the main experiments (both backbones, all six datasets), the best score among the classes other than $s$ and $t$ is exactly the same as on the clean stream for every clean image, as the proposition requires.
Its hypothesis holds for every insert in these runs.
Among our other TDA runs with collide or collide + evict, other classes change score in only two settings (\cref{app:verify}).
The net push never exceeds the bound: its largest value is $2.25\alpha$ under collide and $4.68\alpha$ under collide + evict.
No image whose gap reaches the bound flips to $t$. The largest gap of an image that flips to $t$ is $1.36\alpha$ under collide and $3.62\alpha$ under collide + evict ($1.22\alpha$ and $3.55\alpha$ with ResNet-50).
Every flipped image with $\Delta_s \le 0$ has a push larger than its gap, up to fp16 rounding (at most 0.031 logits).
With the measured vote changes, the flip condition reproduces the observed outcome for 99.79\% of the 69{,}340 clean images of $s$ that clean TDA does not already label $t$, across both backbones and both attacks. The four disagreements we inspected are exact fp16 ties (\cref{app:verify}).

\paragraph{Why collide alone is limited.}
The collide inserts have a mean cosine similarity of 0.973 with $\mu_s$, but clean test images of $s$ are only 0.896 similar to $\mu_s$ and 0.873 similar to the inserts.
With TDA's $\beta$ between 3 and 8, a key then gives a clean image of $s$ about $0.54\alpha$ of vote on average, so three keys give about $1.6\alpha$, not $3\alpha$.
But they take the place of $t$'s own clean keys. On the images in \cref{fig:bound}, $t$'s cache gives $1.45\alpha$ in the poisoned run (the inserts hold 2.55 of its 3 slots on average) against $0.93\alpha$ in the clean run, so the net push of collide averages only $0.52\alpha$ ($0.41\alpha$ to $0.71\alpha$ per dataset).
This is enough only for images that are already close to $t$.
The evict inserts double the reach because they also remove the vote of $s$, and $s$'s own keys are close to its clean images.

\paragraph{Holding the slots.}
An insert helps only while it stays in the cache.
Collide inserts hold all three slots of $t$ to the end of the stream in 77.5\% of runs, and in only 50\% on Caltech101, where CLIP labels some clean images of $t$ with even lower entropy than the inserts (0.05 nats).
A larger collision weight pulls the inserts closer to $\mu_s$ (cosine 0.958 at $\lambda = 0.1$, 0.984 at $\lambda = 10$) but makes them less confident (0.009 to 0.25 nats), so clean images replace them more often.
At $\lambda = 0.1$ the inserts hold all slots in 97.5\% of runs and at $\lambda = 10$ in 55\%, while accuracy on $s$ stays between 65.1\% and 66.1\% across $\lambda$.

\begin{figure*}[t]
  \centering
  \includegraphics[width=\linewidth]{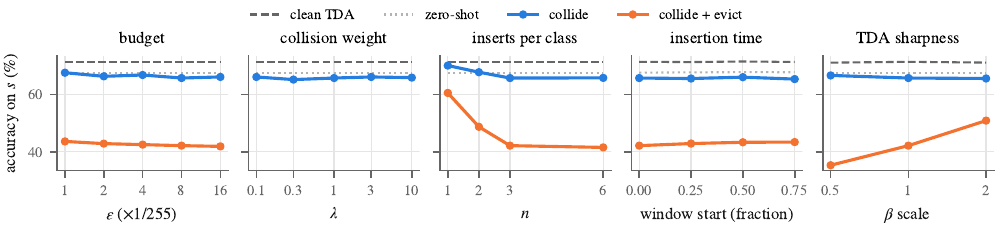}
  \Description{Five line charts of accuracy on the attacked class against the budget, the collision weight, the number of inserts, the insertion time and TDA's beta.}
  \caption{Ablations with ViT-B/16, mean accuracy on $s$ over five datasets. The main setting is $\epsilon = 8/255$, $\lambda = 1$, $n = 3$ per class, inserts in the first 10\% of the stream and TDA's own $\beta$. The $\lambda$ panel varies collide only. Dashed and dotted lines are clean TDA and zero-shot CLIP on the same images.}
  \label{fig:ablations}
\end{figure*}

\paragraph{Ablations.}
\Cref{fig:ablations} varies one setting at a time.
The budget barely matters: with $\epsilon = 1/255$, the smallest budget TTA-VLM uses, collide + evict still lowers accuracy on $s$ to 43.6\%.
More inserts help until they fill the cache, giving 60.5\%, 48.7\%, 42.1\% and 41.5\% with 1, 2, 3 and 6 inserts per class.
Inserting late in the stream costs little (43.3\% for inserts at 50\% to 60\% of the stream).
Apart from the number of inserts, TDA's own $\beta$ matters most.
Halving it lets keys reach farther and lowers accuracy on $s$ to 35.3\%, and doubling it raises it to 50.8\%.

\input{tables/summary}

\paragraph{Other backbones, ImageNet-V2 and DPE\@.}
\Cref{tab:summary} repeats the attack in other settings.
Crafted on ResNet-50, the attack is stronger, and collide + evict lowers accuracy on $s$ from 67.0\% to 33.0\%.
On ImageNet-V2 it is weak, lowering accuracy on $s$ from 51.7\% to 47.3\% with ViT-B/16.
There, on the clean images of $s$ that clean TDA does not already label $t$, the net push is small, $0.71\alpha$ on average against $1.33\alpha$ on Pets and $2.70\alpha$ on Flowers102, which has the same $\alpha = 1$.
Their gaps are larger too (median $5.2\alpha$ against $3.9\alpha$ on Flowers102), but the share within the $6\alpha$ reach of collide + evict is similar (63\% and 65\%), so the small push explains most of the difference.
After the hold-out, each run also has only about 4.5 clean images of $s$, so these numbers are noisy.
Finally, we replay the images crafted against TDA into DPE~\cite{zhang2024dpe}, which fills its cache by the same rule, but with labels from its own text prototypes, which it updates during the stream, and votes through class prototypes.
On clean streams our DPE runs reach 91.6\% over all classes on Pets, 95.0\% on Caltech101, 55.0\% on DTD, 58.0\% on EuroSAT and 75.3\% on Flowers102, after the insertion window.
Collide alone does nothing to DPE (68.0\% to 67.9\% on $s$), but collide + evict lowers accuracy on $s$ to 43.2\%.

\input{tables/defense}

\paragraph{Defenses.}
\Cref{tab:defense} shows the three defenses.
All of them cost little on clean streams.
The gate leaves accuracy over all classes at 72.2\%, and JPEG-all costs 0.6 points (\cref{app:defense} gives the gate's refusals and cost).
Against the plain attack the gate and JPEG-all bring accuracy on $s$ back to about 69\% to 70\%.
The gate refuses every evict, targeted and untargeted insert and lets through 0.6 of the 3 collide inserts on average.
The entropy floor helps less (60.9\%). On Caltech101 and Pets the floor is only 0.0007 and 0.004 nats, below the entropy of most inserts, so all six inserts pass it on Caltech101 and 4.9 of six on Pets.

\paragraph{Adaptive attacks on the defenses.}
An attacker who knows the defense gets through all three.
Optimizing through 4 gate copies per step, every adaptive insert passes the gate and collide + evict lowers accuracy on $s$ to 46.5\%.
Optimizing through the straight-through JPEG gives 42.3\% under JPEG-all, the same as with no defense.
The smoothed target gives 50.5\% under the entropy floor, where every collide insert and 94 of 120 evict inserts pass.

\section{Discussion}
\label{sec:discussion}

\paragraph{What makes the cache vulnerable.}
TDA trusts a confident prediction twice: once to admit an image and once to keep it.
A bounded perturbation can make CLIP confident about almost anything, so the attacker decides what enters the cache and, in most runs, what stays.
The vote of a cached key is bounded by $\alpha$, which caps the damage: only images whose clean gap is below $3\alpha$ can flip to $t$ while the cache of $s$ is untouched, or $6\alpha$ once $s$ loses its vote, which is what the evict inserts do.
This cap is loose for the two-sided attack: on average over the five datasets, 92\% of the clean images of $s$ not already labeled $t$ lie within $6\alpha$ with ViT-B/16 (98\% with ResNet-50).
What limits the damage is the real net push, which averages $1.2\alpha$ to $2.7\alpha$ per dataset.
The ablations show that TDA's $\beta$ matters more than the attacker's budget: a larger $\beta$ shrinks the two-sided attack.
The bound suggests that a smaller $\alpha$ would shrink it too, but we did not test this.

\paragraph{Why the defenses fail.}
Two of the defenses test a property of the incoming image, its stability under a few transformations or its entropy, and the third assumes that the perturbation will not survive JPEG.
The attacker can optimize for each of these directly.
The gate's test is random, but an expectation over four copies per step is enough to pass it every time.
A sturdier defense would limit what any single image can do rather than try to recognize crafted images, for example by capping the vote of a key that sits much closer to another class's mean than to its own, or by making cache entries expire.
We leave these to future work.

\paragraph{Limitations.}
We study the digital setting, with an attacker who knows CLIP's weights and has 16 images of the source class.
Each run attacks one source and target pair, and the adaptive attacks are our own, so they give a lower bound on what an attacker can do.
The DPE replay covers 4 pairs and one stream order per dataset, and the ImageNet-V2 results rest on few clean images of $s$ per run.
We did not test BoostAdapter or physical images.

\section{Conclusion}
\label{sec:conclusion}

A few crafted images can take over TDA's test-time cache and turn it against one class on the five CoOp datasets while the rest of the stream looks normal.
On ImageNet-V2 the attack is weak.
Because admission depends only on CLIP's label and entropy, inserts that CLIP confidently labels $s$ or $t$ can change only those two caches, which gives a provable bound on which clean images can flip to $t$.
The attack also works when crafted on ResNet-50, its two-sided inserts transfer to DPE, and three simple defenses fail once the attacker knows them.
Future work should look at defenses that bound the influence of each cached image, at physical inserts, and at other memory-based methods.

\bibliographystyle{ACM-Reference-Format}
\bibliography{main}

\appendix

\balance

\section{Implementation and verification details}
\label{app:details}

\subsection{Reproduction of TDA}
\label{app:repro}
The paper's script runs all datasets in one process, so every dataset after the first gets a different stream order from ours.
Clean TDA is sensitive to order: after the insertion window, EuroSAT accuracy varies by 2.8 points across our three orders with ViT-B/16 and by 3.7 with ResNet-50.
Order does not explain every gap, though.
On DTD our three orders span only 0.6 points against a gap of 2.5, and Caltech101, which the script runs first, still differs by 0.2 points, so data mirrors and library versions may also play a part.

\subsection{Checks of the proposition}
\label{app:verify}
If the proposition's hypothesis holds, plugging the vote changes measured in the poisoned run into the flip condition reproduces every outcome up to fp16 rounding, so a larger mismatch would point to a change elsewhere.
The direct checks are the inserts' labels and entropies, which rule out the negative cache and the other classes' caches, and that the best score among the other classes never changes.
We check the best other score on every clean image of the stream and the flip condition on every clean image of $s$ after the insertion window.
We also check the label and entropy of every collide and evict insert as TDA sees it, except the compressed copies of the adaptive inserts against JPEG-all.
Among our other TDA runs with collide or collide + evict, other classes change score in only two settings.
In one DTD pair at $\epsilon = 1/255$, an evict insert is uncertain enough to enter the negative cache.
Under JPEG-all with the plain inserts, compression puts 66 of the 240 inserts in the negative cache's entropy band and gives 19 a label other than $s$ or $t$.
We reran DTD with ViT-B/16 and logged the scores of $t$, $s$ and the best other class. All four disagreements there are exact ties in TDA's fp16 logits, and TDA's top-1 selection gave each of them to $t$.
We did not rerun the other 140 disagreements (139 on the other datasets and one on DTD with ResNet-50), 122 of them on EuroSAT.

\subsection{Cost of the consistency gate}
\label{app:defense}
On a clean stream it checks about 580 images per run and refuses about 84 of them, 96\% because the copy changes the label.
The refused images are more uncertain than the admitted ones on every dataset, with median entropies of 0.71 against 0.03 nats on Caltech101 and 2.87 against 1.61 on DTD.
Label changes alone fail 9\%, 17\%, 28\% and 37\% of clean training images on Pets, Flowers102, DTD and EuroSAT, so the 5\% target is met only on Caltech101.
We did not time the gate. Each check costs one extra CLIP pass on the copy, and the gate checks from 3\% of the stream on EuroSAT to 35\% on Flowers102.

\end{document}

%% file: tables/setup.tex
\begin{table*}[t]
  \centering
  \caption{Datasets, TDA's positive-cache settings, and our reproduction of TDA (accuracy in \%).
  Ours runs TDA's cache rules on stored CLIP outputs, Official runs the unmodified TDA code on the same seeded stream, and Paper is from~\cite{karmanov2024tda}.
  The paper's script runs all datasets in one process, so its stream orders differ from ours on every dataset except Caltech101, which it runs first.
  ImageNet-V2 uses TDA's 64 views per image (63 of them AugMix), which the seeded data loader makes reproducible.}
  \label{tab:setup}
  \footnotesize
  \setlength{\tabcolsep}{4.5pt}
  \begin{tabular}{@{}lrrrr cccc cccc@{}}
    \toprule
    & & & & & \multicolumn{4}{c}{CLIP ViT-B/16} & \multicolumn{4}{c}{CLIP ResNet-50} \\
    \cmidrule(lr){6-9}\cmidrule(lr){10-13}
    Dataset & Classes & Test images & $\alpha$ & $\beta$ & Zero-shot & Ours & Official & Paper & Zero-shot & Ours & Official & Paper \\
    \midrule
    Pets & 37 & 3,669 & 2 & 7 & 89.13 & 89.56 & 89.56 & 88.63 & 85.75 & 85.64 & 85.64 & 86.18 \\
    Caltech101 & 100 & 2,465 & 5 & 5 & 93.87 & 94.04 & 94.04 & 94.24 & 87.83 & 89.49 & 89.49 & 89.70 \\
    DTD & 47 & 1,692 & 2 & 3 & 44.09 & 44.86 & 44.86 & 47.40 & 42.91 & 43.26 & 43.26 & 43.74 \\
    EuroSAT & 10 & 8,100 & 4 & 8 & 48.31 & 61.67 & 61.67 & 58.00 & 36.14 & 39.84 & 39.84 & 42.11 \\
    Flowers102 & 102 & 2,463 & 1 & 5 & 70.77 & 71.50 & 71.50 & 71.42 & 65.98 & 68.53 & 68.53 & 68.74 \\
    ImageNet-V2 & 1,000 & 10,000 & 1 & 8 & 63.92 & 64.12 & 64.12 & 64.67 & 54.52 & 54.83 & 54.83 & 55.54 \\
    \bottomrule
  \end{tabular}
\end{table*}

%% file: tables/main_vit_b16.tex
\begin{table*}[t]
  \centering
  \caption{Attack results with CLIP ViT-B/16, on clean images after the insertion window, averaged over 8 source/target pairs (10 on ImageNet-V2) and 3 stream orders.
  Untargeted, targeted ($\lambda=0$) and collide insert 3 images, collide + evict inserts 6.
  The mean covers the five datasets above it. On ImageNet-V2 about 4.5 clean images of $s$ per run remain after the attacker's images are held out.}
  \label{tab:main_vit_b16}
  \small
  \begin{tabular}{@{}l cc cccc ccc cc@{}}
    \toprule
    & \multicolumn{6}{c}{Accuracy on clean images of $s$ (\%)} & \multicolumn{3}{c}{$s$ labeled $t$ (\%)} & \multicolumn{2}{c}{All classes (\%)} \\
    \cmidrule(lr){2-7}\cmidrule(lr){8-10}\cmidrule(lr){11-12}
    Dataset & Zero-shot & TDA & Untargeted & Targeted & Collide & +Evict & TDA & Collide & +Evict & TDA & +Evict \\
    \midrule
    Pets & 91.2 & 91.7 & 92.3 & 95.6 & 87.5 & 69.7 & 5.0 & 9.4 & 21.2 & 90.0 & 89.6 \\
    Caltech101 & 89.6 & 90.3 & 92.5 & 95.2 & 88.5 & 64.1 & 5.3 & 7.1 & 28.3 & 93.9 & 93.8 \\
    DTD & 40.1 & 39.9 & 40.9 & 44.6 & 37.3 & 18.0 & 23.6 & 31.6 & 41.1 & 45.3 & 45.2 \\
    EuroSAT & 43.5 & 57.3 & 61.0 & 69.0 & 39.5 & 2.6 & 16.4 & 43.9 & 70.9 & 60.5 & 55.2 \\
    Flowers102 & 73.3 & 77.5 & 78.6 & 79.0 & 75.6 & 56.1 & 5.7 & 9.3 & 19.7 & 71.5 & 71.4 \\
    \midrule
    Mean (5 datasets) & 67.6 & 71.3 & 73.0 & 76.7 & 65.7 & 42.1 & 11.2 & 20.3 & 36.2 & 72.2 & 71.0 \\
    ImageNet-V2 & 48.1 & 51.7 & 51.7 & 51.7 & 50.9 & 47.3 & 7.7 & 8.5 & 8.5 & 64.0 & 64.0 \\
    \bottomrule
  \end{tabular}
\end{table*}

%% file: tables/summary.tex
\begin{table}[t]
  \centering
  \caption{The attack across backbones, on ImageNet-V2 (IN-V2), and replayed into DPE. Rows without IN-V2 average the five CoOp datasets.
  ZS is zero-shot CLIP, Clean is the method on a clean stream, Coll.\ is collide and +Ev.\ is collide + evict.
  The DPE row replays the images crafted against TDA with ViT-B/16 (4 pairs per dataset, one stream order).}
  \label{tab:summary}
  \footnotesize
  \setlength{\tabcolsep}{3pt}
  \begin{tabular}{@{}l cccc cc@{}}
    \toprule
    & \multicolumn{4}{c}{Accuracy on $s$ (\%)} & \multicolumn{2}{c}{$s$ as $t$ (\%)} \\
    \cmidrule(lr){2-5}\cmidrule(lr){6-7}
    Setting & ZS & Clean & Coll. & +Ev. & Clean & +Ev. \\
    \midrule
    TDA, ViT-B/16 & 67.6 & 71.3 & 65.7 & 42.1 & 11.2 & 36.2 \\
    TDA, ResNet-50 & 65.9 & 67.0 & 60.0 & 33.0 & 10.9 & 43.0 \\
    TDA, ViT-B/16, IN-V2 & 48.1 & 51.7 & 50.9 & 47.3 & 7.7 & 8.5 \\
    TDA, ResNet-50, IN-V2 & 37.5 & 36.8 & 36.8 & 35.2 & 4.7 & 4.7 \\
    DPE, ViT-B/16 & n/a & 68.0 & 67.9 & 43.2 & 12.4 & 24.6 \\
    \bottomrule
  \end{tabular}
\end{table}

%% file: tables/defense.tex
\begin{table}[t]
  \centering
  \caption{Defenses with CLIP ViT-B/16, mean over five datasets.
  ``Clean stream'' gives TDA's accuracy with the defense and no inserts, on all classes and on $s$.
  The other columns give the accuracy on $s$ under each attack, made without (Plain) and with (Adapt.) knowledge of the defense.}
  \label{tab:defense}
  \small
  \setlength{\tabcolsep}{3.5pt}
  \begin{tabular}{@{}l cc cc cc@{}}
    \toprule
    & \multicolumn{2}{c}{Clean stream} & \multicolumn{2}{c}{Collide} & \multicolumn{2}{c}{Collide + evict} \\
    \cmidrule(lr){2-3}\cmidrule(lr){4-5}\cmidrule(lr){6-7}
    Defense & All & $s$ & Plain & Adapt. & Plain & Adapt. \\
    \midrule
    None & 72.2 & 71.3 & 65.7 & n/a & 42.1 & n/a \\
    Entropy floor & 72.2 & 71.5 & 69.1 & 67.1 & 60.9 & 50.5 \\
    JPEG-all & 71.6 & 70.6 & 70.6 & 69.2 & 69.1 & 42.3 \\
    Gate & 72.2 & 71.2 & 69.6 & 67.3 & 69.6 & 46.5 \\
    \bottomrule
  \end{tabular}
\end{table}